\documentclass[sigconf,nonacm]{acmart}

\AtBeginDocument{%
  }

\setcopyright{acmlicensed}
\copyrightyear{2027}
\acmYear{2027}
\acmConference[SenSys '27]
{ACM/IEEE International Conference on Embedded Artificial Intelligence and Sensing Systems}
{May 17--20, 2027}
{Boulder, CO, USA}
\acmDOI{}
\acmISBN{}

\usepackage{multirow}
\usepackage{enumitem}
\usepackage{xcolor}
\usepackage{etoolbox}
\usepackage{subcaption}
\usepackage{booktabs}
\usepackage{tabularx}
\usepackage{array}

\newcommand{\sysname}{mMCUPose}
\newcommand{\baselinename}{\textit{L-Baseline }}
\newcommand{\qbaselinename}{\textit{QL-Baseline }}

\definecolor{coralred}{RGB}{220,80,70}
\definecolor{aquamarine}{RGB}{0,105,92}

\newcommand{\compilefor}{nicole}

\newtoggle{showNicole}
\newtoggle{showMarco}
\newtoggle{showChang}

\toggletrue{showNicole}
\togglefalse{showMarco}
\togglefalse{showChang}

\ifdefstring{\compilefor}{nicole}{
    \toggletrue{showMarco}
    \toggletrue{showChang}
}{}

\ifdefstring{\compilefor}{marco}{
    \toggletrue{showMarco}
}{}

\ifdefstring{\compilefor}{chang}{
    \toggletrue{showChang}
}{}

\newcommand{\mytodo}[1]{%
    \iftoggle{showNicole}
    {\textit{\textcolor{orange!80!black}{[Nicole's TODO] #1}}}
    {}%
}

\newcommand{\marco}[1]{%
    \iftoggle{showMarco}
    {\textit{\textcolor{coralred}{[Marco:] #1}}}
    {}%
}

\begin{document}

\title{Within Budget: Embedded mmWave Human Pose Estimation}

\author{Nicole Rosi}
\affiliation{%
  \institution{Delft University of Technology}
  \city{Delft}
  \country{The Netherlands}}
\email{nrosi@tudelft.nl}

\author{Andreas Nicolaou}
\affiliation{%
  \institution{Delft University of Technology}
  \city{Delft}
  \country{The Netherlands}}
\email{nicolaou.andreas03@gmail.com}

\author{Chang Gao}
\affiliation{%
  \institution{Delft University of Technology}
  \city{Delft}
  \country{The Netherlands}}
\email{chang.gao@tudelft.nl}

\author{Marco Zuñiga Zamalloa}
\affiliation{%
  \institution{Delft University of Technology}
  \city{Delft}
  \country{The Netherlands}}
\email{M.A.ZunigaZamalloa@tudelft.nl}
\renewcommand{\shortauthors}{Rosi et al.}

\begin{abstract}
Millimeter-wave (mmWave) radar is increasingly used for human pose estimation (HPE) because it operates in poor lighting and captures less identifiable information than cameras. 
However, existing models target GPU- and CPU- workstations that consume several tens of watts and cost hundreds of dollars. Moving HPE to microcontrollers (MCUs) would reduce cost and power consumption by an order of magnitude, enabling battery-powered deployment and keeping sensor data on-device. The key challenge is fitting the complete pipeline within MCU memory budgets.
Existing models can exceed the MCU’s flash capacity by $100\times$ and contain operators unsupported by embedded runtimes. 
To address this gap, we present \sysname, to our knowledge the first fully embedded mmWave HPE system, running preprocessing and inference on an MCU with 1 MB of flash and 320 KB of RAM. 
Starting from an established high-end HPE model, we resolve runtime incompatibilities, simplify its architecture, and redesign its temporal backbone to recover accuracy, evaluating the resulting architecture across three public datasets.
Despite a $15.6\times$ reduction in Flash requirements and a $15.3\times$ reduction in RAM requirements relative to the runtime-compatible baseline, preprocessing and inference together still exceed the MCU’s RAM budget.

We then optimize preprocessing and jointly configure the input dimensions, reducing the model’s flash and RAM requirements by $28.4\times$ and $30.4\times$ relative to that same baseline. The complete MCU-side pipeline occupies 202.0 KB of flash and 246.8 KB of RAM while consuming 2.2 W. We evaluate the candidate models on three public datasets and the integrated system on a newly collected dataset from seven participants. 
Following the within-subject evaluation protocol of the high-end model, our MCU system achieves an MPJPE of 5.16 cm on our collected dataset, a 29.0\% increase over the high-end baseline, while producing 8.7 pose estimates per second.
These results show that mmWave HPE can move from high-end computing platforms to an MCU with roughly $30\times$ smaller model memory requirements and computing costs, and $40\times$ lower computing power consumption, with the reported accuracy tradeoff.
\end{abstract}


  
\begin{teaserfigure}
 \includegraphics[width=\textwidth]{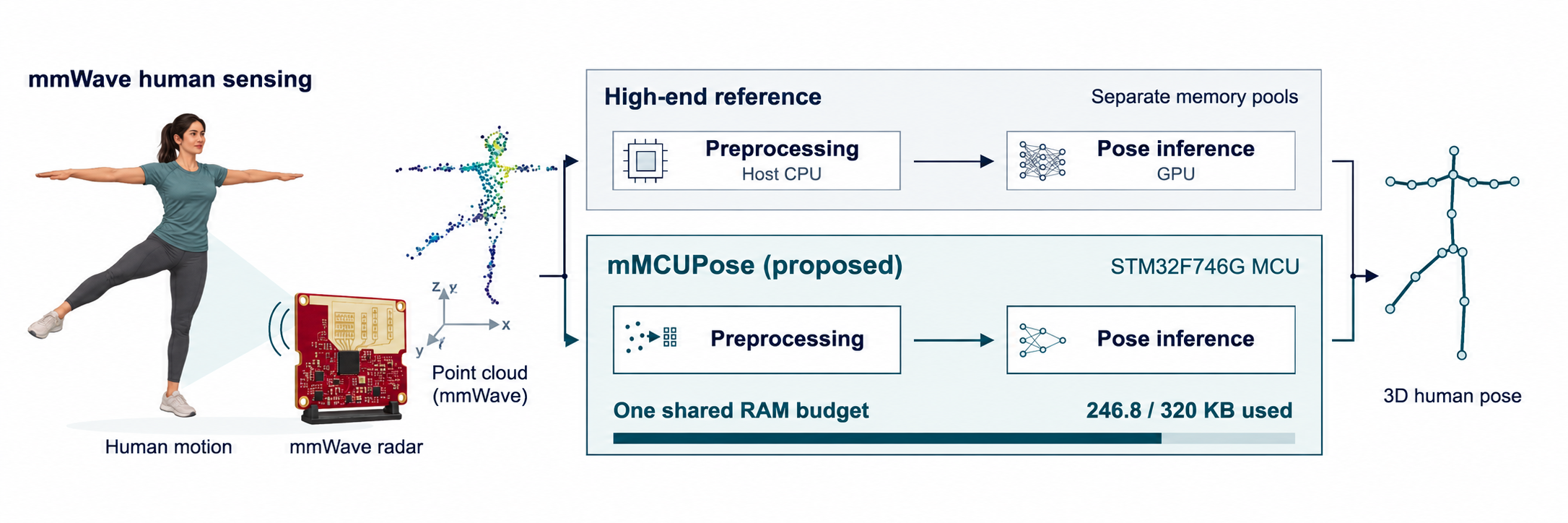}
  \caption{Main contribution. Current systems performing Human Pose Estimation (HPE) with mmWave radars require complex platforms, such as GPUs or CPUs. We propose the first fully embedded system running on a simple MCU, requiring one order of magnitude less memory and power.}
  \label{fig:teaser}
\end{teaserfigure}


\maketitle

\section{Introduction}
\label{section: introduction}

Human sensing systems enable applications including video gaming, fall detection for older adults, rehabilitation, sports coaching, and road safety ~\cite{gaiming, kinetic_microsoft, fall-detection, mars2021, coaching, road-safety}. Today, many of these systems rely on cameras that capture personally identifiable information and are sensitive to lighting conditions. 
Millimeter-wave (mmWave) radar offers an alternative: it operates independently of lighting and captures less identifiable information, potentially enabling more privacy-preserving human sensing \cite{IPSN}.

Among the data representations produced by mmWave radar, sparse point clouds are particularly attractive. They capture three-dimensional position and motion information with relatively few points (\autoref{fig:teaser}), reducing transmission bandwidth and computational requirements ~\cite{FUSE2022}. Despite their sparsity, deep learning models can use point clouds to estimate human joint locations, a task known as human pose estimation (HPE).

However, existing mmWave HPE models predominantly target high-end CPUs and GPUs~\cite{mars2021, mmMesh2021, FUSE2022, mmego2023, msstposenet2026, mmposenlp2022}. These platforms cost hundreds to thousands of dollars and can consume tens to hundreds of watts during inference. When processing takes place remotely, sensor data must also leave the device. Moving HPE to microcontrollers (MCUs) could substantially reduce computing costs and power consumption, enable battery-powered deployment, and keep sensor data under the user’s control.


The key challenge is fitting the complete pipeline within MCU memory budgets. Four obstacles must be addressed:
\begin{itemize}[leftmargin=*]
    \item \textbf{Runtime compatibility}. Existing high-end models contain operators unsupported by embedded runtimes~\cite{tflite2019}. These operations must be implemented or reformulated before the models can execute on an MCU.
    \item \textbf{Flash capacity.} Achieving compatibility is only the first step. The FP32 weights of current models alone can require 4.4–100.5 MB \cite{mars2021, mmego2023}, exceeding our target MCU’s 1 MB flash capacity by approximately $4-100\times$. Moreover, these values provide only a lower bound on model storage because they exclude the computational graph and its associated metadata.
    \item \textbf{RAM capacity.} Volatile memory is also a central constraint: intermediate activations and runtime buffers must fit within 320 KB~\cite{stm32f746disco}. Existing approaches target platforms with several gigabytes of RAM~\cite{mmego2023, mmposefk2024}, but their actual inference memory requirements are often unreported.
    \item \textbf{Point-cloud preprocessing.} Compressing the model alone is insufficient. Radar point clouds require \textit{preprocessing} before \textit{inference}, and both stages must share the MCU’s limited memory and processing capacity.
\end{itemize}

These challenges raise our central research question: \textit{Can the complete mmWave HPE pipeline fit within MCU memory budgets without excessive increases in estimation error or processing latency?}

We address this question with \sysname, which, to our knowledge, is the first fully embedded mmWave HPE system. It acquires point clouds using a TI IWR6843ISK radar and executes preprocessing and inference locally on an STM32F746G MCU with 1 MB of flash and 320 KB of RAM \cite{stm32f746disco, TI_IWR6843}. Our work makes three contributions:

\begin{itemize}[leftmargin=*]
    \item \textbf{Contribution 1: Adapting high-end HPE models to MCU constraints (\autoref{section: Inference Design and Implementation})}. We first resolve unsupported operations to obtain a runtime-compatible baseline. We then systematically remove architectural components, measuring their effects on memory and prediction error, and redesign the temporal backbone to recover accuracy lost during compression. By comparing LSTM, TCN, and SRNN candidates across three public datasets, we identify an SRNN model that requires 15.6$\times$ less flash and 15.3$\times$ less RAM than the runtime-compatible baseline.
    \item \textbf{Contribution 2: Reducing the memory and latency of point-cloud preprocessing (\autoref{section: System Design and Implementation})}. Point-cloud preprocessing is established in mmWave HPE, but its memory and latency requirements have not been characterized when sharing an MCU with inference. A direct MCU implementation of the standard preprocessing pipeline requires 90.7 KB of stack memory, leaving insufficient memory for the compressed model. We fuse point-wise transformations into a single pass and replace intermediate buffers with in-place processing. These changes reduce preprocessing stack usage by 1.8$\times$ (from 90.7 KB to 50.2 KB) and latency by 1.9$\times$ (from 15.8 ms to 8.1 ms), highlighting why preprocessing must be optimized alongside the model.
    \item \textbf{Contribution 3: Building and evaluating the complete embedded system (\autoref{section: System Design and Implementation} and \autoref{section: Implementation and Results})}. 
    Even after these optimizations, preprocessing and inference together exceed the MCU’s RAM budget. We characterize how input dimensions affect accuracy and memory, and derive a memory-sizing model to guide their joint configuration. The final model requires 28.4$\times$ less flash and 30.4$\times$ less RAM than the runtime-compatible baseline. The complete MCU-side implementation, including compiled firmware and support buffers, occupies 202.0 KB of flash and 246.8 KB of RAM while sustaining 8.7 pose estimates per second. It consumes 2.2 W for preprocessing and inference, compared with 84.6 W for the evaluated high-end reference, a 38.5$\times$ reduction. These vast savings in memory and power come at a modest relative accuracy cost: on our seven-participant dataset, mMCUPose achieves MPJPEs of 5.16 cm for seen subjects and 16.8 cm for unseen subjects, respectively 29.0\% and 17.5\% higher than the original high-end model.
\end{itemize}

\section{Problem Definition}
\label{section: Problem Definition}
Developing an MCU-class mmWave HPE system requires two components: a compact regression model that maps point clouds to 3D joint coordinates and a preprocessing pipeline that converts radar point clouds into model-ready inputs. Both must execute within the same limited memory and computation budgets. We characterize the deployment constraints of each component.

\begin{table*}[t]
\centering
\scriptsize
\setlength{\tabcolsep}{3.2pt}
\renewcommand{\arraystretch}{1.12}

\caption{Comparison of mmWave-based HPE models. Reported errors are not directly comparable because they use
different metrics, datasets, and evaluation protocols.}

\label{tab:large-models-comparison}

\resizebox{\textwidth}{!}{%
\begin{tabular}{@{}llrcccccll@{}}
\toprule
\textbf{Model}
& \textbf{Input}
& \shortstack{\textbf{storage (MB)$^\dagger$}}
& \multicolumn{4}{c}{\textbf{Modelling characteristics$^{\dagger\dagger}$}}
& \textbf{Error (cm)}
& \textbf{Dataset}
& \textbf{Reported hardware} \\

\cmidrule(lr){4-7}
&
&
& \shortstack{\textbf{Spatial}\\\textbf{modelling}}
& \shortstack{\textbf{Temporal}\\\textbf{modelling}}
& \shortstack{\textbf{Geometry-aware}\\\textbf{modelling}}
& \textbf{Attention}
&
&
& \\

\midrule

mm-Pose~\cite{mmpose2020}
& heatmaps
& N/R
& \checkmark & -- & -- & --
& 4.50 MAE
& Custom
& N/R (training: Tesla K80) \\

MARS~\cite{mars2021}
& point clouds
& 4.4
& \checkmark & -- & -- & --
& 5.87 MAE
& MARS
& 8\,GB Jetson Xavier NX \\

mmMesh~\cite{mmMesh2021}
& point clouds
& N/R
& \checkmark & \checkmark & \checkmark & \checkmark
& 2.18 MPJPE
& Custom
& 11\,GB GTX 1080 Ti \\

FUSE~\cite{FUSE2022}
& point clouds
& 4.4
& \checkmark & -- & -- & --
& 7.00 MAE
& MARS
& 24\,GB RTX 3090 \\

mmPose-NLP~\cite{mmposenlp2022}
& point clouds
& N/R
& \checkmark & \checkmark & -- & \checkmark
& 2.39/2.62 MAE
& Custom
& N/R (training: Tesla P100) \\

HuPR~\cite{hupr2023}
& heatmaps
& N/R
& \checkmark & \checkmark & -- & \checkmark
& 6.82 MPJPE
& Custom
& N/R \\

mmEgo~\cite{mmego2023}
& point clouds + IMU
& 100.5
& \checkmark & \checkmark & -- & \checkmark
& 4.30 MPJPE
& Custom
& RTX 2060 + Intel i7-9700 \\

mmPose-FK~\cite{mmposefk2024}
& point clouds
& N/R
& \checkmark & \checkmark & \checkmark & --
& 1.80/3.47 MPJPE
& Custom
& N/R (training: 32\,GB GPU node) \\

mmDiff~\cite{fan2024mmdiff}
& point clouds
& 74.0
& \checkmark & \checkmark & \checkmark & \checkmark
& 6.81 MPJPE
& mmBody
& N/R \\

mmHPE~\cite{mmhpe}
& point clouds
& N/R
& \checkmark & -- & -- & --
& 4.50 Avg.
& Custom
& N/R \\

PntPoseAT~\cite{pntposeat2025}
& point clouds
& N/R
& \checkmark & \checkmark & -- & \checkmark
& 6.49 MPJPE
& Custom
& N/R \\

MS-STPoseNet~\cite{msstposenet2026}
& point clouds
& 19.4
& \checkmark & \checkmark & -- & \checkmark
& 5.87/9.58 MPJPE
& MARS/mRI
& RTX 4090 \\

\bottomrule
\end{tabular}%
}

\vspace{1mm}
\parbox{\textwidth}{\scriptsize
$^{\dagger}$ FP32 weight storage is
estimated as four bytes multiplied by the reported number of parameters
and excludes graph metadata. $^{\dagger\dagger}$ Spatial modelling includes using convolutional, graph-based, pointnet-based,
or Transformer architectures. Temporal modelling includes using recurrent
layers, temporal convolutions, ConvLSTMs, or temporal Transformers.
Geometry-aware modelling includes using neighbourhood, anchor, voxel, or kinematic operations. Attention indicates the use of attention mechanisms.}

\end{table*}

\subsection{MCU-Compatible Point-Cloud Inference}
\label{subsection: MCU-Compatible Point Clouds Inference}

Since 2020, mmWave HPE has attracted increasing research attention ~\cite{mmpose2020,mars2021,mmMesh2021,mmposenlp2022,m3track2022,hupr2023,mmego2023,mmposefk2024,pntposeat2025,msstposenet2026}.  Table~\ref{tab:large-models-comparison} summarizes the evolution of these models. Early architectures, such as mm-Pose and MARS, primarily extract spatial features using convolutional and fully connected layers. More recent architectures also capture temporal dependencies using recurrent neural networks (RNNs) or temporal convolutional networks (TCNs), often combined with attention, graph-based processing, or geometric operations. These components improve the models’ ability to represent human poses, but introduce operations, parameters, and intermediate tensors that consume resources at runtime.

Existing models predominantly target high-end CPUs and GPUs. Moving them to MCUs presents two main challenges.

\textbf{Challenge i: Graph compatibility.} Models implemented in TensorFlow or PyTorch can use a substantially broader set of operators and tensor manipulations than embedded runtimes such as TensorFlow Lite for Microcontrollers (TFLM)~\cite{tflite2019}. 
Before deployment, every operation must either be supported by the embedded runtime, implemented as a custom kernel, or reformulated using supported operations.
Removing unsupported components outright may discard information needed for accurate HPE. Thus, model size alone cannot establish deployment feasibility: runtime compatibility must be verified first.

\textbf{Challenge ii: Memory footprint.} Among the models with reported parameter counts in Table 1, FP32 weights alone require an estimated 4.38–100.52 MB, approximately 4–100$\times$ the flash capacity of our target MCU (1 MB)~\cite{stm32f746disco}. Runtime RAM presents a separate obstacle. Intermediate activations and operator buffers must fit within 320 KB. Our measurements show that running an existing mmWave HPE model on a high-end GPU (RTX 4090) allocates approximately 19.5 MB of GPU memory for tensor manipulation only and 2.0 GB when framework overheads are included. This last value is more than three orders of magnitude higher than the RAM available on the MCU.

Satisfying these requirements is not simply a matter of shrinking every component. Flash usage depends largely on stored parameters, whereas peak RAM also depends on the dimensions and lifetimes of intermediate tensors. Consequently, reducing the parameter count does not necessarily reduce peak RAM usage. For example, a component with few parameters can consume substantial RAM, and removing it may affect prediction accuracy differently from removing a parameter-heavy layer. Temporal processing adds another layer of uncertainty: its contribution must be assessed after integer quantization, which may change the relative accuracy of different architectures.

\textit{Which spatial and temporal components must be preserved for accurate HPE? Which ones can be removed or redesigned to satisfy both flash and RAM constraints?} Answering these questions requires understanding each component’s contribution to accuracy and memory, rather than treating model size as a single quantity.

\subsection{MCU-Efficient Point-Cloud Preprocessing}
\label{subsection: MCU-Efficient Point Clouds Preprocessing}

The radar converts raw signal reflections into point clouds before transmitting them to the inference platform (Figure~\ref{fig:teaser}). Each point contains three spatial coordinates, \((x,y,z)\), radial velocity \(v\), and signal intensity \(I\) \cite{point_clouds}. These point clouds require preprocessing for two reasons. 
First, radar frames contain a variable number of detections, whereas HPE models typically require fixed-size inputs. 
Preprocessing must therefore assemble fixed-length sequences with a fixed number of points per frame through temporal windowing, downsampling of dense frames, and upsampling of sparse frames \cite{mars2021, xue2021mmmesh_code, mmposefk2024, 9305931}. 
Second, the measurements may require geometric alignment and standardization. For example, mmPose-FK compensates for the radar’s mounting position and orientation~\cite{mmposefk2024}. More general point-cloud learning pipelines also use normalization~\cite{qi2017pointnetdeeplearningpoint,goyal2021revisitingpointcloudshape}.

These preprocessing operations are established, but moving them from a host CPU to an MCU introduces two resource challenges. We characterize these challenges by reconstructing the open-source preprocessing pipeline from~\cite{mmMesh-HPE2026}, profiling it on our workstation (CPU), and implementing it directly in C on our target MCU.

\textbf{Challenge iii: Shared memory budget}. On the workstation, preprocessing occupies approximately 0.6 GB of host RAM, nearly 2,000$\times$ our target MCU’s entire RAM capacity. This process-level footprint includes Python and imported libraries.
Implementing preprocessing directly in C removes these software dependencies but still requires 90.7 KB of stack memory, accounting for 28.3\% of the MCU’s 320 KB budget. The remaining memory must accommodate inference, making preprocessing a substantial constraint even after removing the host software overhead.

\textbf{Challenge iv: Shared computation budget}. Preprocessing one input sample takes 3.6 ms on the workstation, but 15.8 ms on the MCU. The MCU must also execute inference on the same processor, so preprocessing consumes execution time that would otherwise be available for pose estimation. Inference latency alone therefore cannot determine the update rate of the complete system. Both stages must be summed to determine the latency between successive pose estimates.

Embedded radar systems already perform point-cloud processing for other tasks. For example, TI provides an MCU-based implementation that classifies point clouds into five posture and activity categories: standing, sitting, lying, falling, and walking \cite{ti_radar_pose_fall}. However, this classification pipeline retains only the highest and lowest points from each frame, rather than processing the complete point cloud. Moreover, it does not quantify the resource requirements of preparing point-cloud sequences for skeletal HPE, which regresses multiple joint coordinates. To the best of our knowledge, no prior work has characterized and jointly optimized this combined preprocessing and inference pipeline under MCU memory constraints.

Overall, we can see that model compression alone cannot establish the feasibility of MCU-based HPE: the complete pipeline must satisfy both memory and execution-time constraints. \textit{How can preprocessing share these limited resources with inference while providing the input representation needed for accurate HPE?}

\section{MCU-Compatible Inference Design}
\label{section: Inference Design and Implementation}
This section investigates how to adapt a high-end mmWave HPE model to an MCU while limiting accuracy loss. We proceed in four steps: select a baseline architecture (\autoref{subsection: Selecting the Baseline}), resolve operations unsupported by the embedded runtime (\autoref{subsection: Make It Runnable: Graph Compatibility}), systematically remove architectural components to reduce flash and RAM requirements (\autoref{subsection: Make It Fit: Memory Footprint}), and redesign temporal processing to recover accuracy lost during compression (\autoref{subsection: Recover Accuracy: Temporal-Backbone Design}). Throughout this process, we measure how each change affects prediction error and memory requirements. Section \ref{section: System Design and Implementation} then addresses the additional constraints of executing preprocessing and inference together.

\begin{figure}[t]
    \centering
    \includegraphics[width=0.7\columnwidth]{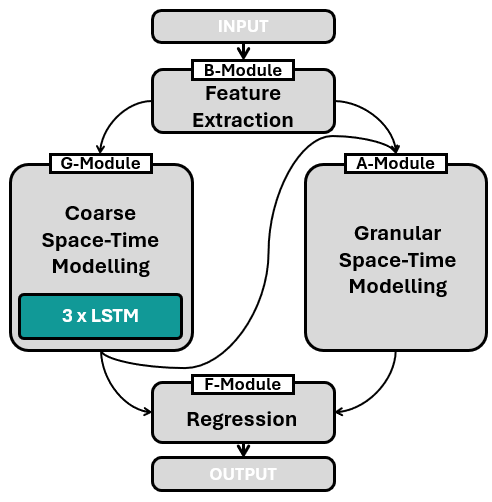}
    \caption{Overview of the L-Baseline architecture. The modules' nomenclature (B, G, A and F) maintains the original referenced baseline~\cite{mmMesh2021}. 
    }
    \label{fig:large-baseline}
\end{figure}

\subsection{Selecting the Baseline}
\label{subsection: Selecting the Baseline}

\autoref{tab:large-models-comparison} presents several architectures that could serve as our starting point. We select mmMesh~\cite{mmMesh2021} for two reasons: high accuracy and architectural breadth.

\textbf{Accuracy}. Both mmMesh and mmPose-FK report low joint-position errors, but their results use different datasets and evaluation protocols. mmMesh, however, has an advantage: a recent comparative study provides additional evidence for its high accuracy~\cite{mmMesh-HPE2026}. Using a common training and evaluation framework, that study compares six models on two public datasets. mmMesh achieves the lowest overall MPJPE on the more challenging of the two datasets, and offers a strong balance of accuracy, latency, and motion smoothness.

\textbf{Architectural breadth}. mmMesh is one of only two studies in \autoref{tab:large-models-comparison} that combine all four modeling components: spatial processing, temporal processing, geometry-aware operations, and attention. This comprehensive architecture lets us measure which components justify their memory cost, rather than starting with a small architecture that already excludes them. Our goal is to determine what must be preserved for accurate HPE and what can be removed to meet MCU constraints.

The original mmMesh reconstructs both a \textit{skeleton} and a body \textit{mesh}. HPE requires only the skeleton coordinates. Thus, following what other SoA studies have done~\cite{mmMesh-HPE2026}, we remove the mesh-reconstruction stage, which reduces computation. We implement this adaptation in TensorFlow and call it \baselinename (\autoref{fig:large-baseline}). Our adaptation achieves an MPJPE of \(3.32\,\mathrm{cm}\) on the control
dataset, \(1.03\times\) that of the original model
evaluated on the same dataset.

\subsection{Make It Runnable: Graph Compatibility}
\label{subsection: Make It Runnable: Graph Compatibility}

The \baselinename cannot execute directly in TFLM because its computational graph contains unsupported operations\footnote{We use Tensorflow v2.14 and Tensorflow Lite for Microcontrollers (TFLM) revision \texttt{437c255b}}. 
Our goal at this stage is to establish runtime compatibility while retaining its architectural components. Reducing memory is the next step.

Although TFLite provides conversion tools~\cite{tflite2019}, TFLM natively supports only a restricted subset of TensorFlow operators. 
Existing TinyML studies commonly address this limitation by designing models exclusively from operations supported by their target runtime~\cite{banbury2021micronetsneuralnetworkarchitectures, mcunet}. 
This strategy does not address our case: Large-Baseline combines several components that contain unsupported operations (Figure~\ref{fig:large-baseline}). 
Removing these components from the start would prevent us from measuring whether their contribution to accuracy justifies their memory cost. We therefore retain the original architectural design and selectively implement or reformulate the operations that prevent execution in TFLM. 

Our approach consists of three steps. First, we adapt \textit{non-trainable operators} while preserving their outputs. Second, we reformulate \textit{trainable operators} that cannot be fully quantized with our selected toolchain. Finally, we quantize the model and verify compatibility by executing a complete inference cycle in a desktop-hosted version of the MCU runtime.

\textbf{Step 1: Adapting non-trainable operators}. The first step is to identify unsupported non-trainable operators: operations with no learned parameters and therefore no weights to quantize. The Large-Baseline has two such operators not supported by our TFLM revision: \texttt{TILE} to replicate tensors and \texttt{TOPK\_V2} to select their largest values. Both operations belong to the anchor-point module (A-module in Figure~\ref{fig:large-baseline}), which extracts fine-grained spatial features. 

While implementing custom kernels for unsupported operators is an established TFLM extension mechanism~\cite{tflite2019}, to the best of our knowledge, no prior work has documented the integration of these specific operators. To address this gap, we adapt the existing TFLite implementations into custom TFLM kernels \cite{jacob2017quantizationtrainingneuralnetworks} and verify that the outputs match those of the original operators on the tested inputs. Consequently, the ported operations preserve prediction error for those inputs. The model’s complete TFLM RAM requirement cannot yet be measured because the trainable 3D convolution, which is explained next, remains unsupported.

\textbf{Step 2: Reformulating trainable operations}. If the large model contains unsupported operations with \textit{learned} parameters, implementing a custom kernel (Step 1) may be insufficient. The conversion toolchain must also support quantizing their weights and activations for
MCU deployment. When this support is unavailable, one option is to replace the operation with supported operations that preserve the component’s role and its input and output interfaces. Unlike porting an operator with identical outputs, as in the prior step, this reformulation changes the computation and requires retraining.

In our \baselinename, \texttt{CONV\_3D}, present in the A-module, contains trainable weights, but the adopted TFLite toolchain does not support its full-integer quantization. 
Building upon prior work that factorizes volumetric 3D convolutions into
sequences of one-dimensional operations
~\cite{li2020anisotropicconvolutionalnetworks3d,jin2015flattenedconvolutionalneuralnetworks}, we replace the original 3D convolutional block with three sequential 1D convolutions, one along each spatial axis. 
Subsequently, a fully connected layer, ReLU activation, and mean pooling produce the representation expected by the temporal backbone. The resulting \textit{per-axis voxel-aggregation} module preserves the input and output interfaces of the original block while relying exclusively on INT8-compatible TFLM kernels. 

On an RTX 4090, the reformulated model achieves an MPJPE of 3.58 cm, 1.08$\times$ that of the original \baselinename on the control dataset~\cite{mars2021}, and occupies 6.4~MB of serialized model storage and 1.6~GB of runtime memory. 

\textbf{Step 3: Quantifying the compatibility cost}. After adapting the unsupported operations, we quantize the model and test the complete graph in the target runtime. This step answers two separate questions: can the model execute, and what accuracy and memory costs result from making it compatible? We call the resulting model \qbaselinename, for Quantized Large-Baseline. This enables us to measure its flash footprint from the binary size of its FlatBuffer and its runtime RAM footprint using TFLM’s built-in memory profiler, ultimately determining whether it satisfies the MCU’s memory constraints. \qbaselinename also enables a more accurate memory profiling because its measurements exclude the substantial framework and runtime overheads associated with high-end platforms. 

We apply full-integer post-training quantization and execute a complete inference cycle in a desktop-hosted build of TFLM. Its FlatBuffer occupies 2284.7 KB, and TFLM’s memory profiler reports a Tensor Arena requirement of 4313.0 KB, approximately 2.3$\times$ and 13.5$\times$ the MCU’s flash and RAM capacities. Its MPJPE is 5.12 cm, approximately 1.5$\times$ that of \baselinename on the control dataset. This error increase reflects the combined effects of architectural reformulation and quantization. 
Runtime compatibility is now established, but the model remains too large. We next test which components can be removed to close the memory gap without sacrificing too much accuracy.

\begin{figure*}[t]
    \centering

    \begin{minipage}[b]{0.545\textwidth}
        \centering
        \subcaptionbox{Structural ablation: Memory-footprint evolution.
        \label{fig:memory-footprint}}{%
            \includegraphics[width=\linewidth]
            {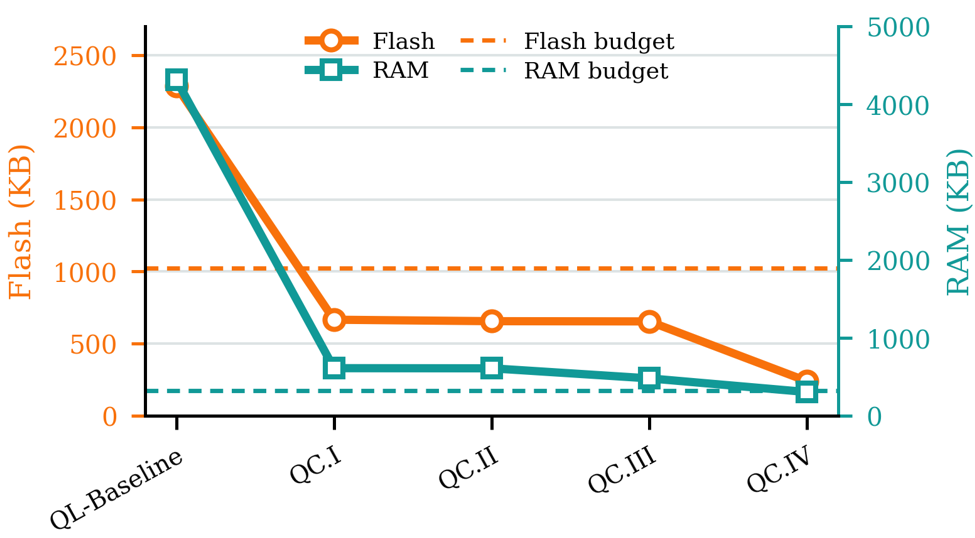}%
        }
    \end{minipage}%
    \hfill
    \begin{minipage}[b]{0.445\textwidth}
        \centering
        \subcaptionbox{Temporal redesign: Prediction-error evolution.
        \label{fig:mpjpe-trajectory}}{%
            \includegraphics[width=\linewidth]
            {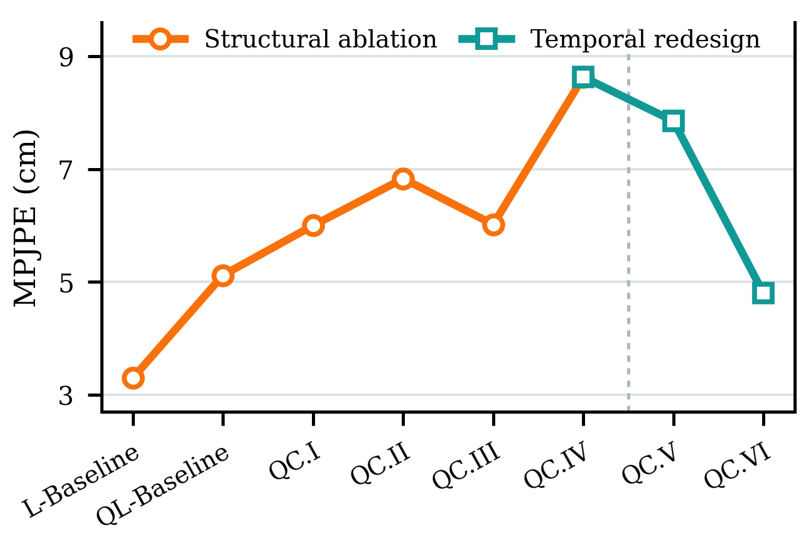}%
        }
    \end{minipage}

    \caption{Memory and prediction-error trade-offs throughout the (a) structural ablation and (b) temporal-backbone redesign.}
    \label{fig:memory-error}
\end{figure*}

\subsection{Make It Fit: Memory Footprint}
\label{subsection: Make It Fit: Memory Footprint}

The \qbaselinename obtained in the prior subsection can execute in TFLM, but it requires significantly more flash and RAM than what our target MCU provides. Reducing both requirements is challenging because flash and RAM depend on different aspects of the architecture. Flash is largely determined by the stored parameters, whereas peak RAM also depends on the dimensions and lifetimes of intermediate tensors. Removing a component may therefore reduce one requirement substantially while having little effect on the other.

\textbf{Limitations of existing approaches}. Hardware-constrained neural architecture search (NAS) can identify compact models within a defined search space ~\cite{king2025micronas, mcunet, liberis2020munasconstrainedneuralarchitecture, qiao2024micronaszeroshotneuralarchitecture}, but it does not directly explain which components of an existing HPE architecture should be retained or removed. Structured pruning can reduce an existing model, but it has predominantly been evaluated on CNN-based architectures~\cite{liu2017networkslimming,luo2017thinet,he2018amc,
liu2019metapruning,li2020eagleeye,liu2019rethinking}. \qbaselinename combines convolutional, recurrent, and dense layers, each contributing differently to flash and runtime RAM. It also includes parameter-free operations that do not increase weight storage but manipulate large intermediate tensors, substantially affecting peak RAM usage. Existing work does not address how to prune these components jointly under hard resource constraints. 

\textbf{Components of mmWave HPE models}. More generally, the above approaches focus on obtaining a compact model; our goal also includes \textit{understanding how individual components used in SoA models affect the accuracy–memory tradeoff}. As Table~\ref{tab:large-models-comparison} shows, almost all models combine spatial feature extraction, such as CNNs, and temporal processing to capture information across frames, such as LSTMs. Attention and geometry-aware operations are less common. These additional components can improve pose estimation, but they also consume memory. Overall, the accuracy–memory tradeoff of all these components on an MCU remains unclear.

\textbf{Guided structural ablation}. One way to study this tradeoff is to train and evaluate every combination of architectural components. However, the number of candidates grows rapidly, and each candidate must be retrained, quantized, and profiled, which can be computationally expensive. Instead, we consider the role and expected memory cost of each component to guide a sequence of removals. We prioritize removing components that may consume substantial memory while contributing less to joint estimation, and measure the effect of each change before proceeding.

Our procedure must account for quantization. In the prior subsection, we quantized the runtime-compatible baseline to measure its embedded memory requirements. Here, each architectural change starts from the unquantized model, and the resulting candidate is trained from scratch and then quantized. This allows us to measure the accuracy and memory tradeoff of each candidate in its intended deployment format. Our structural ablation consists of four steps:

\begin{enumerate}
    \item Remove or simplify one architectural component.
    \item Train the resulting model from scratch on the control dataset.
    \item Apply post-training quantization.
    \item Measure the quantized model’s flash and runtime RAM requirements.
\end{enumerate}

As commonly done in iterative, platform-aware model-compression frameworks~\cite{yang2018netadaptplatformawareneuralnetwork}, we repeat this sequence until obtaining a candidate that satisfies the target MCU's flash and RAM budgets, and compare its prediction error against that of the \baselinename on the control dataset.

With our approach, each change builds on the preceding candidate, so the results depend on the order of the ablations. Compared to more compute-demanding but exhaustive approaches, this guided process exposes the tradeoff at each step, but since it does not evaluate every combination, it may miss a better architecture.

We use the public MARS dataset~\cite{mars2021} to guide the ablation because the dataset used to evaluate the original mmMesh model is not publicly available. MARS contains 40,022 samples, for which we use the original 60\%/20\%/20\% training, validation, and test split. 

\textbf{Ablation results}. The \qbaselinename retains the four original modules: B extracts features from each point, G captures global spatial and temporal information, A captures finer local structure using spatial anchors, and F maps the extracted features to 3D joint coordinates~\cite{mmMesh2021}. Starting from this architecture, we obtain four quantized candidates:

\begin{itemize}[leftmargin=*]
    \item \textit{Iteration I (QC.I)}: Remove the A-module. The A-module captures local spatial structure needed for fine-grained body reconstruction. Since HPE requires joint coordinates rather than a full mesh, we first test whether the remaining modules provide sufficient global representation for HPE. Removing A reduces flash and RAM by 3.4$\times$ and 7.1$\times$ relative to the \qbaselinename, while prediction error increases by 1.8$\times$ compared to the \baselinename. This is the largest memory reduction in the ablation: flash now fits, but the 611.3 KB Tensor Arena still exceeds the MCU’s RAM capacity.

    \item \textit{Iteration II (QC.II)}: Remove the B-module. The B-module originally extracts input features for the G- and A-modules (Figure~\ref{fig:large-baseline}). With A removed, B only provides features to G. Since the G module also has a component to extract features, we test whether it can extract sufficient information without B. This change slightly improves the flash reduction, from 3.4$\times$ to 3.5$\times$, with no change in the reported 7.1$\times$ RAM reduction. Error increases from 1.8$\times$ to 2.1$\times$ that of the \baselinename. Thus, removing B provides little memory benefit and comes at an accuracy cost. Since we aim to have the simplest candidate, we still remove B\footnote{We do not evaluate the alternative path that retains B, but it would be a reasonable strategy to consider in an exhaustive search.}.

    \item \textit{Iteration III (QC.III)}: Remove attention. Attention assigns weights to point features before aggregation, but its intermediate operations may increase runtime memory. Since several HPE models operate without attention, we test whether it benefits our reduced candidate. Removing attention improves the RAM reduction from 7.1$\times$ to 9.0$\times$, while the flash reduction remains 3.5$\times$. Error decreases from 2.1$\times$ to 1.8$\times$ that of \baselinename. Thus, on the control dataset, attention increases runtime memory without improving the accuracy of this candidate.

    \item \textit{Iteration IV (QC.IV)}: Reduce the temporal backbone. The remaining model uses three stacked LSTM layers to process temporal information.  Stacking recurrent layers enables higher-level representations of an input sequence~\cite{graves2013speech}; however, it also introduces additional parameters and computation. We replace the stack with a single LSTM layer to test whether the additional depth is necessary. The resulting candidate, QC.IV, requires 9.5$\times$ less flash and 14.1$\times$ less RAM than \qbaselinename, making it the first candidate to satisfy both memory budgets. Its prediction error, however, increases to 2.6$\times$ that of \baselinename.
\end{itemize}

\autoref{fig:memory-footprint} and~\autoref{fig:mpjpe-trajectory} summarize the changes in memory and error respectively. Removing the A-module provides the largest memory saving, bringing the model within the flash budget. Reducing the LSTM stack is the next major step, which brings the model within the MCU’s RAM budget. The resulting model fits, but its prediction error is 2.6$\times$ that of \baselinename. Can we recover some of this accuracy without exceeding the MCU’s memory constraints? In the next subsection, we revisit the temporal backbone to answer this question.

\subsection{Recover Accuracy: Temporal-Backbone Redesign}
\label{subsection: Recover Accuracy: Temporal-Backbone Design}

Structural ablation produces a model that fits within the MCU’s memory budgets, but its prediction error is 2.6$\times$ that of the \textit{\baselinename}. Rather than increasing model complexity again, \textit{we investigate whether changing the type of temporal computation can recover accuracy}. Specifically, we compare alternative temporal backbones while keeping the spatial architecture and input dimensions fixed.

\textbf{Rethinking temporal processing}. Gated recurrent architectures such as LSTMs improve
long-term memory, but their gates introduce additional parameters and
arithmetic operations compared with simpler recurrent cells. Moreover,
LSTMs can be sensitive to low-precision quantization because errors may
accumulate across both layers and time steps
~\cite{rusci2022acceleratingrnnbasedspeechenhancement,
li2021quantizationrecurrentneuralnetworks}. Consequently, a temporal
backbone that performs well in full precision may provide a less
favorable accuracy--memory trade-off after post-training
quantization (PTQ).

Our approach preserves temporal processing but changes how it is implemented. We compare the single-layer LSTM obtained through structural ablation with two alternatives: a Temporal Convolutional Network (TCN) and a Simple Recurrent Neural Network (SRNN). The TCN replaces recurrence with temporal convolutions, whereas the SRNN retains recurrent processing with fewer gates and parameters than an LSTM. Although LSTMs and TCNs have been explored in high-end mmWave HPE models~\cite{mmMesh2021,msstposenet2026}, their relative performance on mmWave point-cloud sequences after integer quantization under MCU memory constraints remains insufficiently understood. Furthermore, to our knowledge, simple recurrent neural networks (SRNNs) have not been evaluated as temporal backbones for mmWave skeletal HPE. Furthermore, to our knowledge, simple recurrent neural networks (SRNNs) have not been evaluated as temporal backbones for mmWave skeletal HPE. Our evaluation shows that this overlooked alternative offers a better accuracy–memory tradeoff than the LSTM- and TCN-based designs previously explored in mmWave HPE.

Each candidate is trained from scratch and then quantized before evaluating its prediction error and memory requirements. We first compare the candidates on MARS, our control dataset, and then assess their performance across three public datasets: MARS, MM-Fi, and mRI \cite{mars2021,mmfi2023,mri2022}, to determine whether the observed tradeoff holds beyond the dataset used to guide the ablation.

\textbf{Temporal-backbone results}. We implement the three candidates with the same spatial configuration, but they exhibit different accuracy–memory tradeoffs:

\begin{itemize}[leftmargin=*]
    \item \textit{LSTM (QC.IV)}. The single-layer LSTM retains input, output, and forget gates to provide expressive temporal memory, but introduces additional parameters and arithmetic operations. This candidate satisfies both memory budgets when evaluated alone, but its prediction error is 2.6$\times$ that of the \baselinename on the control dataset.
    \item \textit{TCN (QC.V)}. Replacing the LSTM with temporal convolutions reduces model storage to 82.7 KB and runtime RAM to 284.5 KB. Its prediction error is 2.4$\times$ that of \baselinename. The TCN therefore offers the smallest flash footprint among the tested candidates, but recovers relatively little of the accuracy lost during structural ablation.
    \item \textit{SRNN (QC.VI)}. Replacing the LSTM with a simpler recurrent layer reduces model storage to 146.8 KB and runtime RAM to 281.6 KB. Its prediction error is 1.4$\times$ that of the \baselinename (Figure~\ref{fig:memory-error}-b), compared with 2.6$\times$ for the LSTM candidate. The SRNN therefore has both lower error and lower flash and RAM requirements than the reduced LSTM candidate. It also achieves lower error and slightly lower RAM usage than the TCN. 
\end{itemize}

\begin{figure}[t]
    \centering
    \includegraphics[width=0.9\columnwidth]{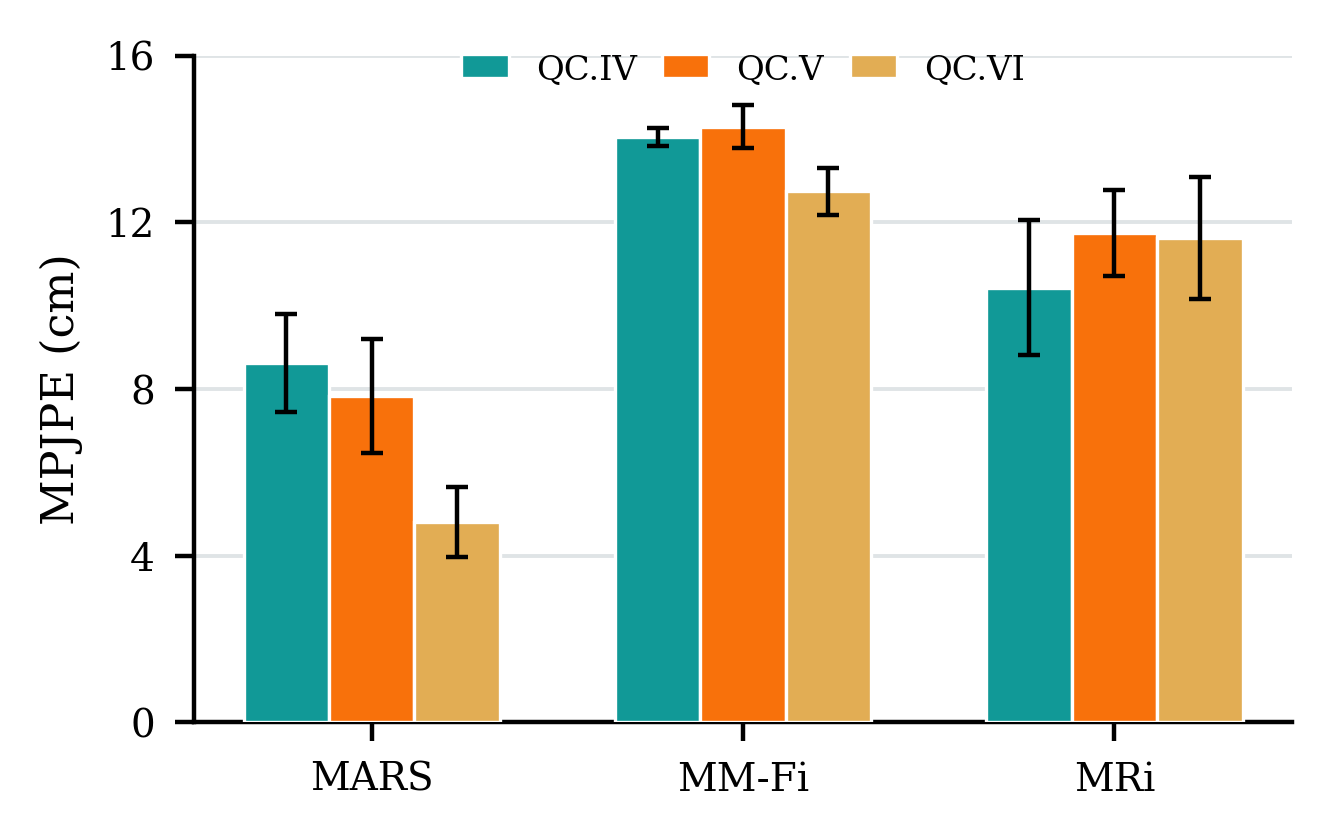}
    \caption{MPJPE of the three MCU-compatible temporal-backbone designs across MARS, MM-Fi, and MRi.}
    \label{fig:3dataset-error}
\end{figure}

To assess consistency across datasets, we evaluate the three public datasets. Figure~\ref{fig:3dataset-error} supports selecting the SRNN (QC.VI): it achieves the lowest prediction error among the MCU-compatible candidates on two of the three datasets. 

We therefore select QC.VI as the candidate offering the most consistent accuracy–memory tradeoff for system integration. Its spatial feature extractor, temporal backbone, and regression head retain the common processing stages identified in Table~\ref{tab:large-models-comparison}, while replacing the original architecture’s more expensive temporal processing.

These results show that accuracy lost during compression can be partially recovered without restoring the original model’s size. The selected model now fits within the MCU’s memory budgets, but inference alone is not the complete pipeline. Point-cloud preprocessing must share the remaining RAM and processing time. \textit{Can these components operate together within the same MCU budget?} The next section addresses this constraint.

\begin{figure*}[t]
    \centering
    \includegraphics[width=\textwidth]{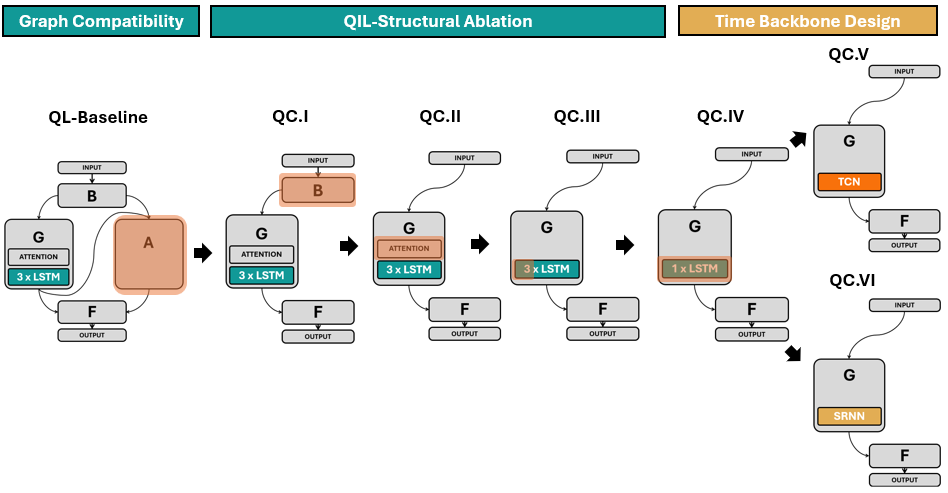}
    \caption{Overview of the inference-design process: we first transform L-Baseline into the TFLM-compatible QL-Baseline, then progressively analyze the removal of components to satisfy the flash and RAM budgets (QC.I--QC.IV), and finally, evaluate alternative temporal backbones (QC.V--QC.VI). The red boxes mark the components removed at each step. For example, from QL-Baseline to QC.I, we remove the A component, and hence, it is marked as red.}
    \label{fig:inference-design-and-implementation}
\end{figure*}

\section{Embedded Preprocessing and System Integration}
\label{section: System Design and Implementation}
Section~\ref{section: Inference Design and Implementation} produces an HPE model that satisfies the MCU’s flash and RAM budgets when evaluated alone. A complete system, however, must also convert variable-size radar point clouds into model-ready inputs. Preprocessing and inference must share the same memory and processor. This
section therefore first reduces preprocessing memory and latency without changing the input dimensions (\autoref{subsection: Preprocessing Design and Implementation}). We then derive an analytical memory model and use it together with an ablation study to optimize input dimensions, so that both components fit in memory (\autoref{subsection: Preprocessin-and-Inference Integration on MCU}).

\subsection{Preprocessing Design and Implementation}
\label{subsection: Preprocessing Design and Implementation}

Subsection~\ref{subsection: MCU-Efficient Point Clouds Preprocessing} establishes why preprocessing becomes a deployment obstacle on an MCU. On our workstation (CPU), the Python implementation occupies approximately 0.6 GB of host RAM, which maps to only 1.5\% of the available RAM and takes 3.6 ms per sample. A direct C implementation of the preprocessing pipeline on the MCU, which we call the \textit{standard implementation}, removes Python and library overhead but still requires 90.7 KB of stack usage, which is 28.3\% of the MCU’s capacity, and takes 15.8 ms per sample. The same MCU must also execute the inference of QC.VI, which requires 281.6 KB of RAM and takes 226.0 ms at the reference input size. Together, preprocessing and inference require 372.3 KB of RAM, exceeding the MCU’s 320 KB capacity. Thus, although each component fits individually, they cannot coexist within the available memory.

\textbf{Where the resources go}. The standard implementation treats sequence clipping, coordinate transformation, point duplication, sort-and-clip, normalization, and range computation as separate stages. Consequently, each point is repeatedly read, transformed, and written as it passes through the pipeline. Moreover, operations such as point duplication require intermediate buffers that coexist with the final output buffer, thereby increasing peak RAM usage.  Porting the operations to C therefore removes the host software overhead, but retains avoidable memory allocations and data movement. We address these costs through \textit{loop fusion} and \textit{buffer reuse}, preserving the preprocessing transformations while changing how they are scheduled and where their outputs are stored.

\begin{itemize}[leftmargin=*]
\item\textit{Loop fusion}. Coordinate transformation, normalization, and range computation can be applied together when processing each point. We fuse these operations into a single traversal: each point is read once from the initial 5-D representation, \((x,y,z,D,I)\), transformed, and written once as a 6-D vector into its final location, \((x',y',z',R,D',I')\). Here, \(R\) is range, \(D\) is radial velocity, and \(I\) is signal intensity. This eliminates the separate intermediate tensors used by the standard pipeline. 

\item\textit{Reusing buffers}. Fusing operations reduces repeated data movement, but the remaining preprocessing stages can still allocate separate buffers. We instead reuse a single statically allocated FP32 workspace sized for the final \(F \times P \times N\) representation, where \(F\) is the number of frames, \(P\) the number of points per frame, and \(N\) the number of features. Raw point clouds are collected and processed within this workspace. This avoids allocating a separate output buffer for each transformation.
\end{itemize}

\textbf{Resource evaluation.} The resulting preprocessing pipeline, called \textit{single-pass execution}, is evaluated against the standard (MCU) implementation, using samples from the control dataset. 
We measure execution latency using the MCU's hardware cycle counter.

Together, loop fusion and buffer reuse reduce the maximum additional stack usage from \(90.7\,\mathrm{KB}\) to \(50.2\,\mathrm{KB}\), a \(1.8\times\) reduction, and the average latency from \(15.8\,\mathrm{ms}\) to \(8.1\,\mathrm{ms}\), a \(1.9\times\) reduction.

These optimizations reduce preprocessing stack usage to 50.2 KB, but the selected model still requires 281.6 KB. Together, they still exceed the MCU’s 320 KB capacity even before accounting for any other system allocations. The next subsection addresses this remaining memory gap by jointly configuring the \textit{input dimensions} of preprocessing and inference.

\begin{figure*}[t]
    \centering

    \begin{minipage}[b]{0.37\textwidth}
        \centering
        \subcaptionbox{Temporal frames.%
        \label{fig:input-ablation-frames}}{%
            \includegraphics[width=\linewidth]
            {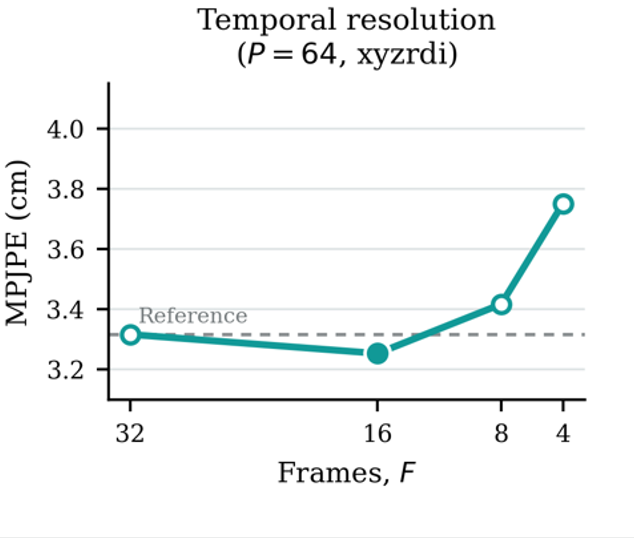}%
        }
    \end{minipage}%
    \hfill
    \begin{minipage}[b]{0.30\textwidth}
        \centering
        \subcaptionbox{Points per frame.%
        \label{fig:input-ablation-points}}{%
            \includegraphics[width=\linewidth]
            {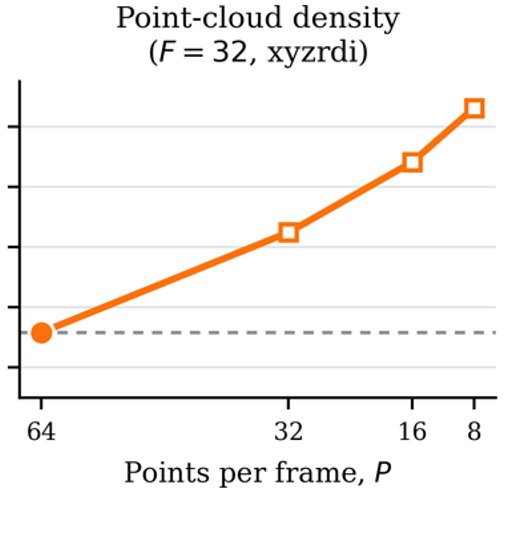}%
        }
    \end{minipage}%
    \hfill
    \begin{minipage}[b]{0.31\textwidth}
        \centering
        \subcaptionbox{Point-feature combinations.%
        \label{fig:input-ablation-features}}{%
            \includegraphics[width=\linewidth]
            {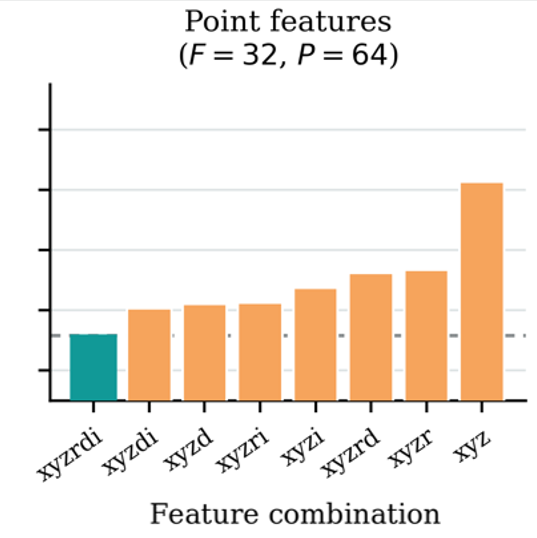}%
        }
    \end{minipage}

    \caption{Input-ablation results for the number of temporal frames
    (a), points per frame (b), and point-feature combinations (c).
    Filled markers and bars indicate the selected configuration.}
    \label{fig:input-ablation}
\end{figure*}

\subsection{Preprocessing-and-Inference Integration}
\label{subsection: Preprocessin-and-Inference Integration on MCU}

Until now, we have optimized preprocessing and inference while keeping the input dimensions fixed. Together, these two components require \(331.8\,\mathrm{KB}\) of RAM, which is more than our MCU’s \(320\,\mathrm{KB}\) can host. Moreover, this value is only a lower bound, as it excludes buffers used for radar-to-MCU communication and other runtime allocations. 

Both preprocessing and inference footprints depend on the input size: preprocessing must store the raw and processed point-cloud sequences, while inference allocates intermediate tensors whose dimensions depend on that sequence~\cite{njor2025fastdataawareneural}. The remaining challenge is to reduce the input enough to fit the complete pipeline while preserving the information needed for accurate HPE. 

Since the model architecture varies with the input configuration, exploring different configurations requires deploying and executing a potentially large number of models on the MCU, making the process time-consuming. We then develop a mathematical estimate that predicts processing-and-inference RAM's requirements for a given input configuration, allowing to exclude a priori those combinations that do not fit the device. Only when the analytical estimate is lower than the MCU's RAM, we test the algorithm with hardware in the loop.

\textbf{Mathematical estimate.} Let \(I=(F,P,N)\) denote the input configuration. The preprocessing and inference's memory requirement \(RAM_\mathrm{PI}\) is
\begin{equation}
    \label{eq: RAM-PI}
    RAM_{\mathrm{PI}}(I)=TA(I)+PB(I),  
\end{equation}
where \(TA(I)\) is the inference Tensor Arena and \(PB(I)\) is the preprocessing memory requirement. These quantities are obtained for QC.VI through a small calibration process, which is described in~\autoref{section: Sizing Equation}.  

When $RAM_{PI}$ is higher than MCU's RAM budget, the HPE algorithm does not fit the device, allowing us to discard most unsuitable input configuration in advance. However,~\autoref{eq: RAM-PI} provides only a lower bound on the complete firmware's RAM requirements, as it excludes additional allocations whose memory requirements are unknown a priori. Consequently, some configurations may still exceed the MCU's RAM budget even when $RAM_{PI}$ is below the available capacity.

\textbf{Selecting the input configuration.} Selecting a good input configuration requires understanding which input dimensions can be reduced with the smallest increase in prediction error.

Inspired by Pavllo et al.~\cite{pavllo20193dhumanposeestimation}, we conduct an input ablation study by independently varying (F), (P), and (N) from the reference configuration (32,64,6), while keeping the other two dimensions fixed:

\begin{itemize}[leftmargin=*]
    \item \textbf{Temporal frames:} \(F\in\{4,8,16,32\}\), with \(P=64\) and \(N=6\).

    \item \textbf{Points per frame:} \(P\in\{8,16,32,64\}\), with \(F=32\) and \(N=6\).

    \item \textbf{Point features:} \(xyz\) combined with every subset of \(\{r,d,i\}\), with \(F=32\) and \(P=64\); \(r\), \(d\), and \(i\) denote range, Doppler velocity, and signal intensity.
\end{itemize}

We perform the input ablation on L-Baseline as an accuracy
proxy, training and evaluating a separate model for each config-
uration on the control dataset. This choice isolates the effect of
reducing the input information from the accuracy degradation in-
troduced by architectural simplification, although the resulting configuration may not be
optimal for every derived architecture.

\autoref{fig:input-ablation} shows three trends. First, 16 frames yield the lowest error among the temporal windows tested on the control dataset (\autoref{fig:input-ablation-frames}). Second, reducing point-cloud density increases error (\autoref{fig:input-ablation-points}). Third, removing point features also increases error (\autoref{fig:input-ablation-features}). Within this ablation, the results favor shortening the temporal window while preserving spatial density and feature diversity. We therefore select \((F,P,N)=(16,64,6)\).


Results and Implications. Applying the selected configuration, (F,P,N)=(16,64,6), to QC.VI yields an analytical RAM footprint of 169.6 KB, subsequently validated through hardware-in-the-loop measurements. Compared with the original 331.8 KB, this represents a 1.9$\times$ reduction, leaving 150.4 KB of the MCU's 320 KB RAM budget available for the remaining system allocations.

The next section examines whether this final joint configuration supports a complete system with real-time radar acquisition and point-cloud transfer.

\section{Implementation and Evaluation}
\label{section: Implementation and Results}
Section~\ref{section: System Design and Implementation} and~\autoref{section: Inference Design and Implementation} develop preprocessing and inference components that fit together on the target MCU. We now integrate radar acquisition and point-cloud transfer to build the complete system. We first explain the sensing configuration and its resource constraints (\autoref{subsection: Radar Settings and Digital Signal Processing}), then present the evaluation methodology and the resulting accuracy and resource trade-offs (\autoref{subsection: Evaluation Methodology} and \autoref{subsection: Experiments and Results}).

\begin{figure}[t]
    \centering
    \includegraphics[width=1\columnwidth]{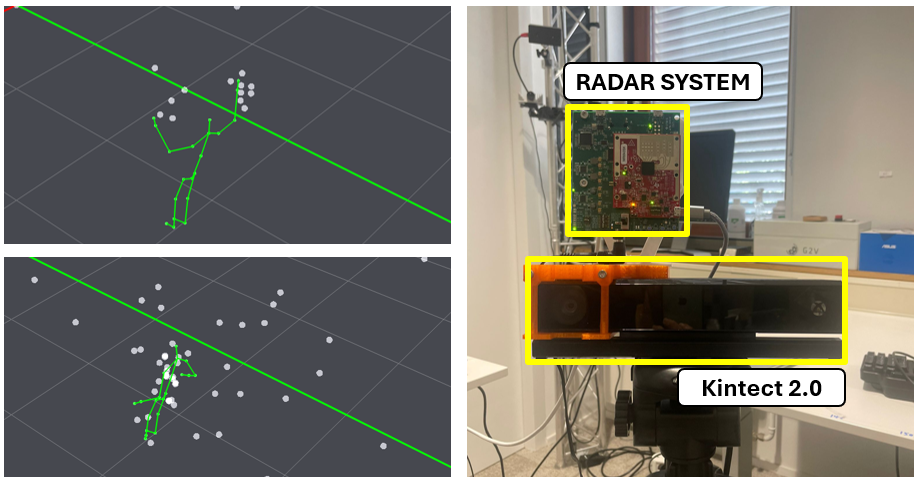}
    \caption{Ground-truth data-collection setup (right), and representative radar point clouds produced using the CFAR (top left) and Top-K (bottom left) DSP variants.}
    \label{fig:gt-system}
\end{figure}

\subsection{Radar Acquisition and MCU Integration}
\label{subsection: Radar Settings and Digital Signal Processing}
Human pose estimation requires spatial information to locate body joints and temporal information to follow their movement. The radar configuration determines how much of this information is captured, but also how much memory the radar needs to process each frame. Thus, we select a configuration that preserves spatial detail, while fitting within the radar’s memory budget; we then verify that the resulting point-cloud stream can be transferred to the inference MCU.

\subsubsection{Sensing Requirements and Radar Configuration}
Radar-based HPE uses reflections from the human body. Because body parts such as wrists and hands are only a few centimeters wide, the radar should resolve distances of a few centimeters. Motion information is also useful: reported average and peak velocities for ordinary limb movements, including moving and grasping, range from approximately 0.51 to 0.92 m/s~\cite{mazzarella2024object,liu2022reaching}. These values provide context for selecting the radar configuration.

Two configuration parameters directly affect the sensing--memory
trade-off when the remaining waveform and sampling parameters are fixed. The number of ADC samples, \(N_{\mathrm{ADC}}\), determines the sampled bandwidth and range resolution. The number of chirp loops, \(N_{\mathrm{loops}}\), affects Doppler resolution. Increasing either parameter also increases the data that the radar must store and process. 

For a TDM-MIMO configuration collecting complex INT16 samples, the raw ADC-frame size is
\[
M_{\mathrm{ADC}}
=
4N_{\mathrm{ADC}}N_{\mathrm{loops}}N_{\mathrm{RX}}N_{\mathrm{TX}},
\]

where \(N_{\mathrm{RX}}\) and \(N_{\mathrm{TX}}\) are the numbers of active receiving and transmitting antennas~\cite{ti_iwr6843_dsp}. The reference configuration uses \(N_{\mathrm{ADC}}=192\) and \(N_{\mathrm{loops}}=128\)~\cite{xue2021mmmesh_code}. With four receivers and three transmitters, this produces approximately 1.2 MB per raw frame, exceeding the IWR6843ISK’s 768~KB of L3 memory~\cite{TI_IWR6843} \footnote{This constraint concerns the radar’s internal memory, separate from the RAM of our target MCU performing preprocessing and inference (STM32’s 320 KB SRAM)}. We must therefore reduce the ADC samples $N_\mathrm{ADC}$, the chirp loops $N_\mathrm{loops}$, or both.

Existing mmWave HPE systems use \(N_{\mathrm{ADC}}\) values ranging from 64 to 256 and \(N_{\mathrm{loops}}\) values ranging from 32 to 128~\cite{mars2021,hupr2023, pntposeat2025, xue2021mmmesh_code,wu2025mmhpe}. However, prior work does not always justify the selection of these parameters. We prioritize range resolution because joint localization depends on the spatial distribution of reflections. 

With our chirp slope of 81 MHz/µs and ADC sampling rate of 4.4 MHz, having \(N_{\mathrm{ADC}}=192\) provides a theoretical range resolution of approximately 4.2 cm~\cite{point_clouds}. Reducing \(N_{\mathrm{ADC}}\) would coarsen this resolution, potentially making reflections from some body parts harder to distinguish. We instead reduce $N_{loops}$ from 128 to 32, decreasing the raw ADC-frame size from 1.2 MB to 294.9 KB. This brings the acquisition data within the radar’s 768 KB L3-memory budget while leaving capacity for the radar cube and the remaining DSP buffers and intermediate data structures.

Reducing the chirp loops coarsens Doppler resolution to approximately 0.49 m/s, potentially limiting sensitivity to slow movements and providing a coarse sampling over the typical body speed range of 0.51 to 0.92 m/s. We accept this loss to preserve spatial resolution, considering that Doppler is an auxiliary input. 

\subsubsection{Point-Cloud Generation and Transfer}
\label{subsubsection: Radar DSP}
The radar converts raw samples into point clouds using its DSP pipeline. The original mmMesh selects the 128 strongest range–Doppler cells to obtain a consistent number of points despite changes in reflected signal energy~\cite{mmMesh2021}. This avoids the large variations in detection count that can arise from threshold-based selection.

In our evaluation, however, the above mmMesh approach produces visibly noisier detections than constant false alarm rate (CFAR) detection (Figure~\ref{fig:gt-system}). Thus, we use CFAR, which produces an average of 12 points per frame in this setting. Preprocessing then converts these variable-size clouds into the fixed-size inputs required by the model, as described in~\autoref{section: System Design and Implementation}.  Only the resulting point clouds are transferred to the STM32 via UART. 


\subsection{Evaluation Methodology}\label{subsection: Evaluation Methodology}

We ask two questions: how much pose accuracy is lost when moving from the high-end model to mMCUPose, and whether the complete implementation operates within the target MCU’s resource constraints. We compare \sysname~with \baselinename as the high-end reference.

\begin{figure}[t]
    \centering
    \includegraphics[width=1\columnwidth]{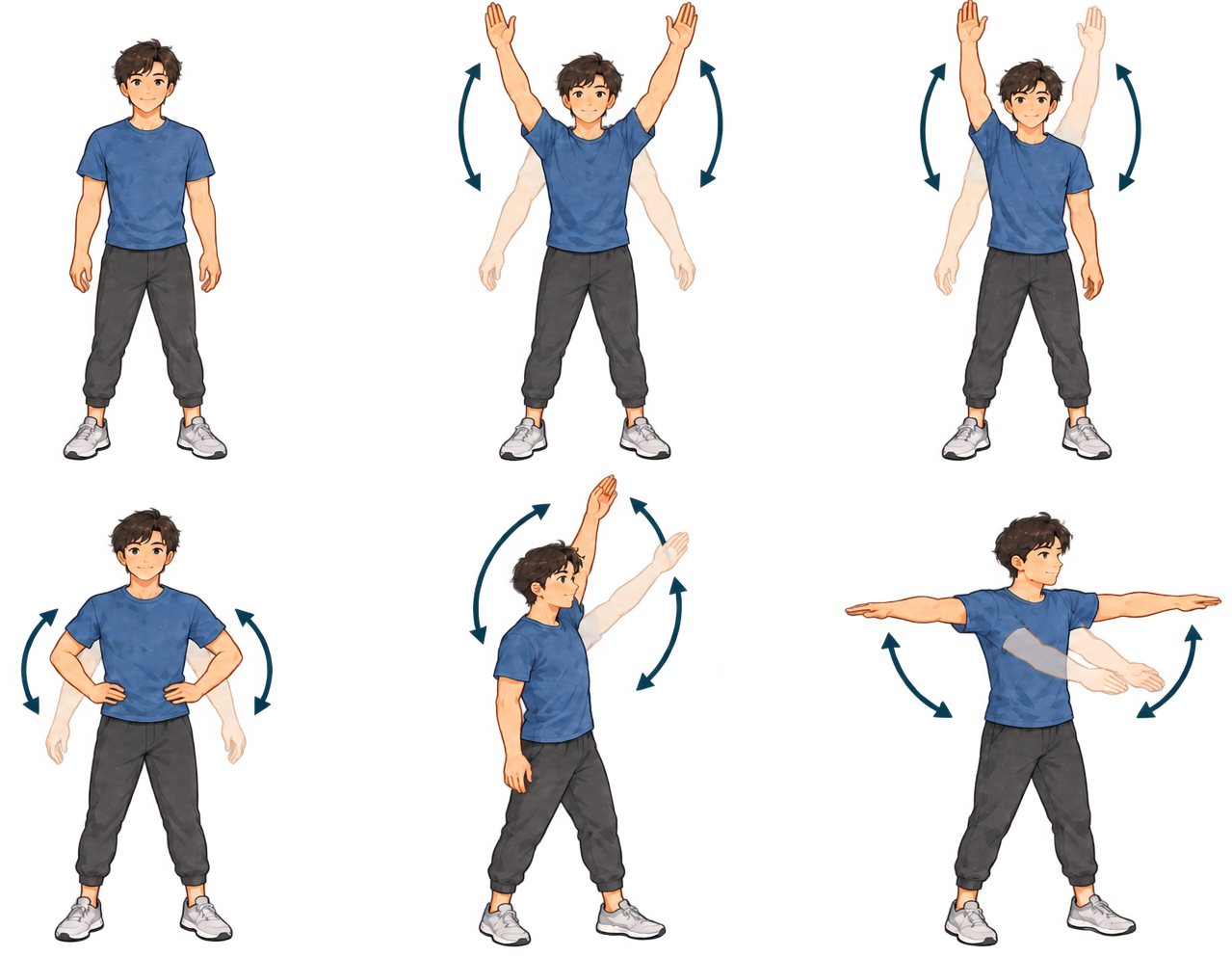}
    \caption{We collect the mMCUPose dataset in our laboratory from seven participants performing the six movements illustrated above.}
    \label{fig:custom-dataset}
\end{figure}

\textbf{Dataset and subject splits}. We collect a new dataset using the IWR6843ISK configuration described in Section~\ref{subsection: Radar Settings and Digital Signal Processing}. A Microsoft Xbox One Kinect 2.0 sensor provides reference joint coordinates. The dataset contains seven participants performing the six movements shown in~\autoref{fig:custom-dataset}, for a total of 313,108 samples.

Subjects 1–4 form the seen-subject group. We partition their recordings into training, validation, and test sets using a 60\%/20\%/20\% split. Subjects 5–7 form the unseen group and provide 133,358 samples used exclusively for testing.

\textbf{Models and training}. L-Baseline provides the high-end accuracy reference, while mMCUPose is the final INT8 model integrated with embedded preprocessing. After considering different hyperparameter configurations, we train both architectures on our RTX 4090 workstation using the following configuration: batch size 128, learning rate $5\cdot 10^{-4}$,  weight decay $0.01$, and MSE loss~\cite{mmMesh-HPE2026}.


\textbf{Evaluation scope}. The original mmMesh evaluation trains and tests on the \textit{same participants}~\cite{mmMesh2021}, i.e., within-subject evaluation. We perform the same evaluation but additionally evaluate participants excluded entirely from training and validation, i.e., the unseen group without retraining. 

\subsection{Results and Implications}
\label{subsection: Experiments and Results}

\begin{figure}[t]
    \centering
    \includegraphics[width=0.9\columnwidth]{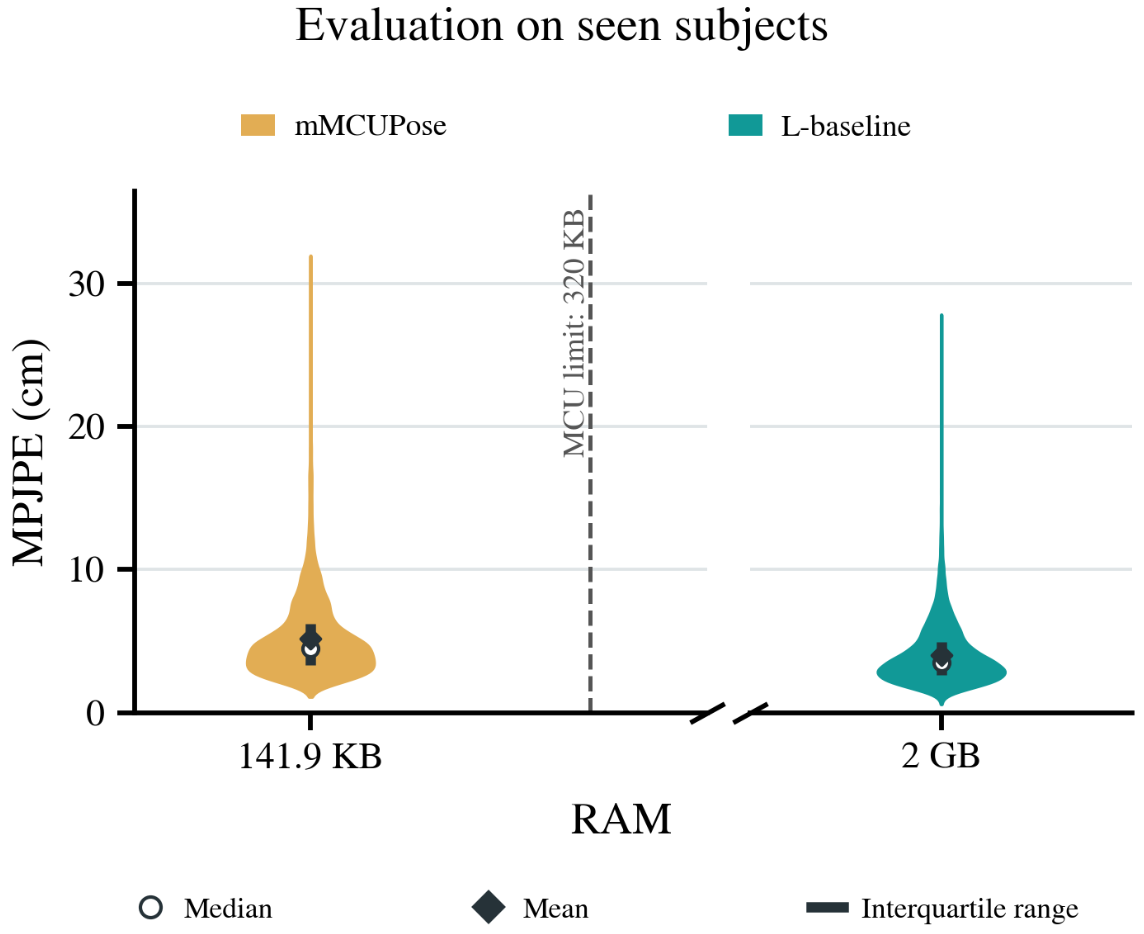}
    \caption{MPJPE distributions on the MMCUPose seen-subject test set versus model RAM usage (logarithmic scale). The evaluation compare mMCUPose (INT8) and L-Baseline (FP32).}
    \label{fig:mmcupose-evaluation}
\end{figure}

\begin{figure}[t]
    \centering
    \includegraphics[width=1\columnwidth]{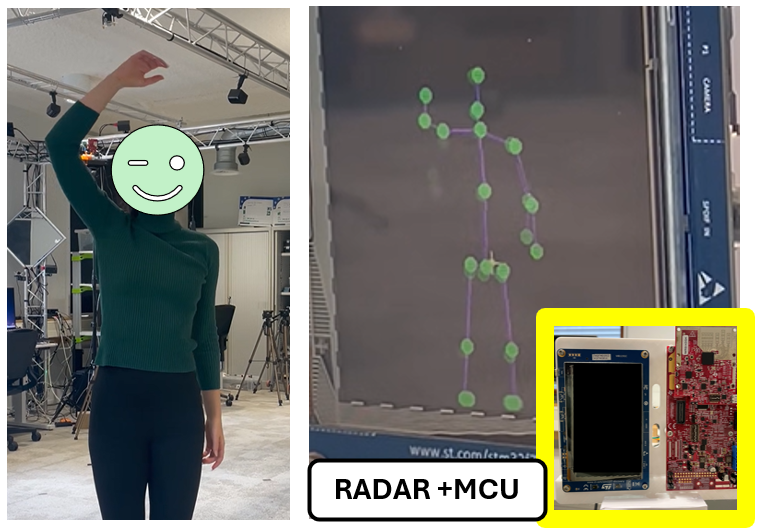}
    \caption{mMCUPose performing preprocessing and inference in real time on an MCU}
    \label{fig:demo-operational}
\end{figure}

\textbf{Accuracy on seen participants}. Table~\ref{tab:final-results} shows that mMCUPose achieves an MPJPE of 5.16 cm, compared with 4.00 cm for L-Baseline. Moving preprocessing and inference to the MCU therefore increases joint-position error by 1.16 cm, or 29.0\%, on the seen-subject test set. Figure~\ref{fig:mmcupose-evaluation} shows the corresponding error distributions and memory footprints. The error distributions are similar, while inference RAM decreases from a 2 GB GPU allocation, including framework overhead, to 141.9 KB for MCU inference. An example of mMCUPose operating in real time is shown in Figure~\ref{fig:demo-operational}.

\textbf{Accuracy on unseen participants}. On the three held-out participants, mMCUPose achieves an MPJPE of 16.80 cm, compared with 14.30 cm for L-Baseline. The absolute difference increases to 2.50 cm, while the relative error penalty is 17.5\%.

Both models perform substantially worse on unseen participants: MPJPE is approximately 3.3$\times$ and 3.6$\times$ the seen-participant value for mMCUPose and L-Baseline, respectively. Thus, the generalization gap is present in both the high-end and compressed architectures. It is important to recall that the original mmMesh work did not test on unseen participants. 

\textbf{Embedded resource use}. The preprocessing and inference
components require \(80.5\,\mathrm{KB}\) of flash, while our analytical
model estimates their combined RAM footprint at \(169.6\,\mathrm{KB}\). After including the compiled firmware and every auxiliary buffers, the
complete implementation occupies 202.0 KB of flash and 246.8 KB of RAM, remaining within the MCU's 1 MB
flash and 320 KB RAM budgets.  The system sustains 8.7 pose estimates per second. These results demonstrate that point-cloud preprocessing and skeletal HPE inference can execute locally on the target MCU, without offloading either computation to a host.

\begin{table}[t]
    \centering
    \caption{MPJPE for seen and unseen subjects in the collected dataset.}
    \label{tab:final-results}
    \begin{tabular}{lccc}
        \toprule
        \textbf{Model}
        & \textbf{Quantized}
        & \shortstack{\textbf{Seen subjects}\\\textbf{MPJPE (cm)}}
        & \shortstack{\textbf{Unseen subjects}\\\textbf{MPJPE (cm)}} \\
        \midrule
        L-Baseline & No  & 4.00 & 14.30 \\
        mMCUPose   & Yes & 5.16 & 16.80 \\
        \bottomrule
    \end{tabular}
\end{table}

\section{Related Work}
\label{section: Related Work}
While MCU-based mmWave HPE remains largely unexplored, prior work has demonstrated mmWave classification in MCUs. We discuss this work and compare it with our system in Subsection~\ref{subsection: mmWave, Deep Learning and MCUs}. Furthermore, TinyML has a longer history, but its models and optimization techniques have been developed predominantly for image-based neural networks. We provide a concise comparison with this broader body of work in Subsection~\ref{subsection: Images, Deep Learning and MCUs}.

\subsection{mmWave, Deep Learning and MCUs}
\label{subsection: mmWave, Deep Learning and MCUs}

The vast majority of progress on embedded deep learning has focused on image-based models, while mmWave TinyML has received comparatively less attention. In 2022 and 2023, Yadav et al. introduced tinyRadar in two successive works \cite{tinyradar2022, tinyradarhgr2023}, first deploying an 8-bit quantized CNN on a TI IWR6843 Cortex-R4F for activity classification, then adapting it to hand gesture recognition on the TI IWRL6432 Cortex-M4. In 2024, Ronco et al. adopted a different approach,
developing a custom Cortex-M33-based platform to deploy TinyissimoRadar, a CNN for in-ear gesture recognition~\cite{tinyssimo2024}. These three studies perform classification, which is fundamentally different from HPE, since HPE performs more complex regressions. Consequently, the classification accuracies reported by existing models (94.9\%--96.4\%) cannot be compared directly with MPJPE. 

The cited classification models report model-storage footprints of approximately 1.44–37 KB. These values should be distinguished from runtime RAM, which must also accommodate inputs, intermediate activations, and preprocessing buffers. Our work characterizes and jointly optimizes these allocations for point-cloud-based skeletal HPE.

\subsection{Images, Deep Learning and MCUs}
\label{subsection: Images, Deep Learning and MCUs}
Image- and mmWave-TinyML have developed along different paths to define their architecture design principles. While image-based deep learning has reached consensus on architectural design principles thanks to well established benchmarks~\cite{russakovsky2015imagenetlargescalevisual}, comparable consensus has not yet been reached for mmWave deep learning, even for high-end models. 

Unsurprisingly, these differences are reflected in the current state of image- and mmWave-TinyML. Image-based TinyML already includes manually designed efficient
architectures,
general-purpose compression and quantization techniques
~\cite{han2016deepcompressioncompressingdeep, jacob2017quantizationtrainingneuralnetworks}, and
hardware-aware automated architecture design
~\cite{mcunet,banbury2021micronetsneuralnetworkarchitectures, mcunetv2}.
In contrast, mmWave TinyML remains represented by the small number of
task-specific classification systems presented earlier
~\cite{tinyradar2022,tinyradarhgr2023,tinyssimo2024,ti_radar_pose_fall}. 

For image-based systems, MCU-scale HPE has also begun to emerge~\cite{10546821,st_movenet2026,han2026stickfigure}. Existing models require between 296.1 and 2359.3 KB of flash storage, at least 3.7$\times$ the model storage required by \sysname. They use between 232.0 and 936.8 KB of RAM, at least 1.6$\times$ our model’s RAM footprint. 
These systems estimate 2D poses from individual RGB frames, whereas \sysname~ regresses 3D joint coordinates from point-cloud sequences. 

\section{Conclusion}
\label{section: Conclusion}

We present \sysname, to the best of our knowledge, the first radar-based human pose estimation system running entirely on a low-cost MCU. Achieving this requires addressing the complete processing pipeline, from point-cloud preprocessing to neural inference, under stringent memory and computational constraints. Our approach follows three main steps: adapting unsupported operators to the MCU runtime, progressively compressing and quantizing the inference architecture, and jointly optimizing preprocessing and temporal input configuration to satisfy a shared memory budget. Each step introduces distinct design trade-offs between compatibility, resource consumption, and prediction accuracy.

Starting from L-Baseline, a high-end model requiring 8136.6~KB of model storage, 2.6~GB of RAM for preprocessing and inference, and 84.6~W of processing power on a GPU equipped workstation, we first introduce QL-Baseline to achieve compatibility with the MCU inference runtime. This architectural adaptation reduces model storage by 3.6$\times$ and memory requirements by more than three orders of magnitude. We then progressively compress QL-Baseline to obtain \sysname, further reducing model storage RAM requirements by roughly 15$\times$. Finally, by optimizing point-cloud preprocessing and temporal input configuration, we enable end-to-end execution within the MCU's memory constraints.

The resulting implementation occupies 202.0~KB of flash, including the compiled application code, and 246.8~KB of RAM, including all runtime buffers. MCU processing consumes 2.2~W and delivers pose estimates at 8.7~Hz. On our collected dataset, \sysname achieves MPJPEs of 5.16~cm and 16.8~cm on seen and unseen subjects, respectively.

The resource reduction achieved by mMCUpose with respect to the high-end baseline comes at the cost of increased inference latency, from 13.2~ms to 115.0~ms (8.7$\times$), and moderately higher prediction errors: MPJPE increases from 4.00~cm to 5.16~cm (29\%) on seen subjects and from 14.30~cm to 16.8~cm (17\%) on unseen subjects. Meanwhile, processing power consumption decreases from 84.6~W to 2.2~W, a 38.5$\times$ reduction.

Overall, \sysname demonstrates that 3D mmWave radar-based human pose estimation can be executed entirely on a resource-constrained MCU. Through systematic architectural adaptation, model compression, and joint preprocessing--inference optimization, it becomes possible to substantially reduce memory and power requirements while maintaining practical inference latency and limiting the loss in prediction accuracy.


\section{Ethic and Privacy}
\label{section: Ethic and Privacy}
This study involves human participants. Our research group previously obtained ethics approval for a related project. The data used in this study were collected after that project's completion, following the procedures established in its original protocol. We asked for project amendment but due to changes in the research scope, we are initiating a new ethics review application. All collected data have been anonymized and are handled in accordance with the data protection procedures specified in the original protocol.

\section{Use of Generative AI}
\label{section: Use of Generative AI}
Generative-AI tools, including ChatGPT and Cursor, were used to support
this research. Specifically, they assisted with brainstorming
methodological alternatives, identifying candidate literature,
implementing, debugging, and inspecting code, analysing data, generating and
formatting plotting scripts, and checking manuscript coherence. The
authors retain responsibility for the final research decisions,
reported results, and manuscript content.

\bibliographystyle{ACM-Reference-Format}
\bibliography{sample-base}

\appendix
\section{Sizing Equation}
\label{section: Sizing Equation}
The MCU’s RAM capacity is a hard system constraint; satisfying it requires estimating the combined peak RAM of point-cloud preprocessing and inference. Although this quantity can be obtained through hardware-in-the-loop profiling, repeatedly profiling every input configuration would slow the search. We therefore develop a peak-RAM model specific to our implementation to efficiently narrow the search for feasible input dimensions. 

As stated in
Subsection~\ref{subsection: Preprocessin-and-Inference Integration on MCU},
we model the peak RAM of the preprocessing--inference subsystem as
\begin{equation}
    \label{eq:peak-RAM}
    RAM_{\mathrm{PI}}(I) = PB(I) + TA(I),
\end{equation}
where \(PB\) comprises the received FP32 point-cloud window, the
processed FP32 input tensor, and the point-duplication scratch buffer,
while \(TA\) is the Tensor Arena required by TFLM. This subsystem-level
estimate does not represent the complete firmware RAM footprint. It excludes additional Tensor Arena capacity reserved as a safety margin, UART buffers, other global and static variables, initialized data, and the firmware’s heap and stack reservation. These allocations are included in the complete firmware
measurement reported in Section~\ref{section: Implementation and Results}.

\subsection{Peak Buffer Estimation}
\label{subsection: Pre-processing Buffer Estimation}

The MCU allocates an FP32 buffer to store the fixed-size tensor
produced by preprocessing, together with a temporary workspace
used during point duplication. Excluding small variables, stack,
and alignment overheads, the resulting memory requirement is

\begin{equation}
    \label{eq: input-buffer}
    PB(I) = 4FPN + B_{scratch},
\end{equation}

where \(F\) is the number of frames, \(P\) is the point capacity
per frame, and \(N\) is the number of features per point.
The first term accounts for the FP32 preprocessing output,
while \(B_{scratch}\) represents the temporary workspace
required for point duplication. In our implementation,
\(P=64\), \(N=6\), and \(B_{scratch}=3.1\) KB.
Additionally, \(F=32\) before the input-ablation study
and \(F=16\) afterward. Quantization writes directly
into TFLM's input tensor within \(TA\), avoiding
the allocation of an additional INT8 buffer.

\begin{figure*}[t]
    \centering

    \begin{minipage}[t]{0.48\textwidth}
        \centering
        \includegraphics[width=\linewidth]
        {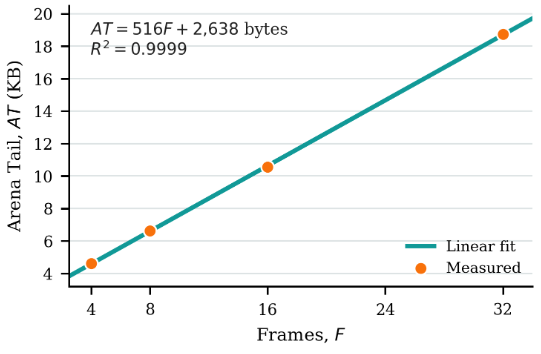}
        \captionof{figure}{Measured Arena Tail as a function of the
        temporal input dimension \(F\), together with the fitted linear
        model.}
        \label{fig:arena-tail-scaling}
    \end{minipage}
    \hspace{0.03\textwidth}
    \begin{minipage}[t]{0.34\textwidth}
        \centering
        \includegraphics[width=\linewidth]
        {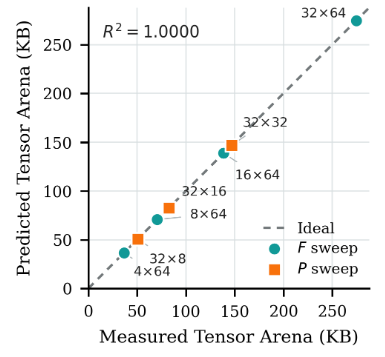}
        \captionof{figure}{Tensor Arena values estimated by the derived
        memory model against measurements for seven \((F,P)\)
        configurations.}
        \label{fig:arena-validation-law}
    \end{minipage}

\end{figure*}

\subsection{Tensor Arena Estimation}
\label{subsection: Tensor Arena Estimation}
Once the INT8 input sample is passed to the neural network, it undergoes a set of transformations defined by the graph, producing intermediate activations whose size strongly influences \(TA\). Consequently, \(TA\) is also a function of \(F\), \(P\) and \(N\). However, predicting \(TA\) solely from input dimensions is more difficult and requires knowing how the adopted library executes the implemented architecture on the target hardware. This limitation is explicitly acknowledged by Banbury et al. in their TFLM-based NAS study~\cite{banbury2021micronetsneuralnetworkarchitectures}. Although their search uses an analytical estimate of working memory, the resulting models do not consistently approach the imposed memory limits because the estimate cannot fully capture the graph-dependent variability introduced by TFLM's scheduling and memory management. Lin et al. address this limitation through tighter system--algorithm co-design~\cite{mcunet}. They develop their own optimized inference engine, TinyEngine, and integrate it directly with the architecture-search loop. For each sampled architecture, TinyEngine determines the deployment schedule and computes its peak activation-memory requirement, allowing candidates that exceed the memory budget to be rejected during the search. Because the same scheduler subsequently generates the deployed implementation, this estimate closely reflects the model's actual on-device activation footprint. Additionally, these works freeze the input dimensions in advance and study how peak memory changes with architectural choices. Our approach takes a complementary path: we first fix the model architecture and then vary only its input dimensions. Because our objective is not to derive an estimator that generalizes across architectures, a small number of calibration measurements is sufficient to obtain an estimate of how \(TA\) varies with the input dimensions. 

At inference time, TFLM partitions \(TA\) into an "Arena Head" (\(AH\)) and "Arena Tail" \(AT\)\footnote{TFLM also supports a Temporary region for short-lived
allocations, which we exclude because no temporary allocations were
observed during the profiled execution of our model.}\cite{tflmOnlineMemoryAllocation}:
\begin{equation}
    \label{eq: tensor-arena}
    TA = AH + AT
\end{equation}

The Arena Head, \(AH\), contains the principal non-persistent allocations, including the model's input and output tensors, intermediate activations, and scratch buffers required by operator kernels. The memory planner reuses regions of \(AH\) for buffers whose lifetimes do not overlap, thereby reducing the peak Tensor Arena footprint.

Ignoring tensor-alignment and memory placement overheads, \(AH\) can be approximated as the maximum memory simultaneously required by the live tensors and the scratch buffer of the active operator:
\begin{equation}
\label{eq: arena-head-estimate}
\begin{aligned}
\widehat{AH}(F,P,N)
=
\max_{i} \Bigg[
    &M(o_i;F,P,N,\boldsymbol{\Theta}) \\
    &+\sum_{t_j\in W(i)}
    S(t_j;F,P,N,\boldsymbol{\Theta})
\Bigg].
\end{aligned}
\end{equation}
where \(i\) is the execution index of operator \(o_i\), and
\(M(o_i;F,P,N,\boldsymbol{\Theta})\) is the total scratch-buffer
memory required by its kernel. This requirement depends on the input
dimensions \((F,P,N)\) and the fixed architectural hyperparameters
\(\boldsymbol{\Theta}\). For each tensor \(t_j\), let \([b_j,d_j]\)
denote its lifetime, where \(b_j\) and \(d_j\) are the
execution indices at which it is produced and last consumed. The tensor
working set at step \(i\) is therefore
\(W(i)=\{t_j\mid b_j\leq i\leq d_j\}\), comprising all non-persistent
tensors that must simultaneously reside in the Arena Head.
Finally, \(S(t_j;F,P,N,\boldsymbol{\Theta})\) denotes the byte size of
\(t_j\), with the same dependencies on the input dimensions and
architecture.

Intuitively, \(AH\) is obtained by finding the execution step \(i\) that maximizes the sum of live tensor sizes and the operator’s scratch requirement, depending both on flatbuffer and kenrel implementation.

For QC.VI, inspection of the FlatBuffer is sufficient to reveal that the peak live
tensor set consists of two simultaneously alive \texttt{INT8} tensors,
each with dimensions \([F,1,P,64]\). No operator scratch allocation
contributes to this peak. Therefore, ignoring small alignment and
memory-planner placement overheads, Equation~(\ref{eq: arena-head-estimate})
reduces to
\begin{equation}
    \label{eq: AH-SRNN29kq}
    \widehat{AH}
    = 2\cdot F\cdot P\cdot\theta_{SRNN},
    \qquad \theta_{SRNN}=64,
\end{equation}
which depends bilinearly on the input dimensions $F$ and $P$, as well as on the width of the SRNN layer. 

The Arena Tail, \(AT\), unlike the Arena Head, contains persistent runtime allocations that
remain valid throughout inference. Since allocated components are too runtime-specific to extrapolate a compact equation like~(\ref{eq: AH-SRNN29kq}), we estimate \(AT\) starting from a general assumption. For the fixed QC.VI
architecture, our measurements show that \(AT\) is independent of \(P\)
over the tested configurations and grows approximately linearly with
\(F\). We therefore model it as 
\begin{equation}
    \label{eq: AT}
  AT = aF + b,
\end{equation}
where $a$ and $b$ can be identified by fitting Arena Tail measurements at two different values of $F$.

\subsection{Calibrating and Assessing the Memory Model}
Combining Equations~(\ref{eq: AH-SRNN29kq}) and~(\ref{eq: AT}), the
Tensor Arena is estimated as
\begin{equation}
    \label{eq: TA-final}
    \widehat{TA}(F,P)
    =2F P\theta_{SRNN}+aF+b
\end{equation}
This model applies to the fixed QC.VI architecture\footnote{For QC.VI, the resulting estimate is independent of \(N\) because the
peak allocation is determined by intermediate tensors,
rather than by the input tensor. However, our measurements only validate it at \(N=6\).}. 

Using target-MCU measurements of QC.VI's \(TA\), \(AH\), and \(AT\)
for seven combinations of \(F\) and \(P\)
(Table~\ref{tab:arena-measurements}), we estimate the coefficients
\(a\) and \(b\) and assess the model's agreement with the measured
configurations.

First, the measured \(AH\) values
agree with the relationship derived in
Equation~(\ref{eq: AH-SRNN29kq}). Second, we fit the coefficients \(a\)
and \(b\) in Equation~(\ref{eq: AT}) using the measured \(AT\) values
obtained at multiple values of \(F\). As shown in
Figure~\ref{fig:arena-tail-scaling}, the resulting empirical model,
\(\widehat{AT}(F)=516F+2638\), closely fits the measurements, with
\(R^2=0.9999\).

Finally, we substitute the fitted coefficients into
Equation~(\ref{eq: TA-final}) and compare the resulting
\(\widehat{TA}\) estimates with the measurements for all seven
\((F,P)\) configurations. Figure~\ref{fig:arena-validation-law} shows
close agreement between the estimated and measured values, supporting
the memory model within the tested architecture, runtime, and input
configurations.
\begin{table}[t]
  \centering
  \caption{Measured Tensor Arena breakdown for QC.VI while varying \(F\) and \(P\), with \(N=6\).
  No temporary allocations were observed.}
  \label{tab:arena-measurements}
  \begin{tabular}{rrrrr}
    \toprule
    \(F\) & \(P\) & \(TA\) (bytes) & \(AH\) (bytes) & \(AT\) (bytes) \\
    \midrule
     4 & 64 &  37{,}492 &  32{,}768 &  4{,}724 \\
     8 & 64 &  72{,}324 &  65{,}536 &  6{,}788 \\
    16 & 64 & 141{,}888 & 131{,}072 & 10{,}816 \\
    32 &  8 &  51{,}940 &  32{,}768 & 19{,}172 \\
    32 & 16 &  84{,}708 &  65{,}536 & 19{,}172 \\
    32 & 32 & 150{,}244 & 131{,}072 & 19{,}172 \\
    32 & 64 & 281{,}316 & 262{,}144 & 19{,}172 \\
    \bottomrule
  \end{tabular}
\end{table}

\end{document}